%% file: main.tex
\documentclass[11pt]{article}
\usepackage[preprint]{acl}
\usepackage{times}
\usepackage{latexsym}
\usepackage[T1]{fontenc}
\usepackage[utf8]{inputenc}
\usepackage{microtype}
\usepackage{inconsolata}
\usepackage{graphicx}
\usepackage{amsmath,amssymb,amsthm}
\usepackage{booktabs}
\usepackage{enumitem}
\usepackage{xcolor}
\usepackage{url}
\usepackage{tikz}
\usetikzlibrary{arrows.meta,calc,positioning}
\usepackage{algorithm}
\usepackage{algpseudocode}

\newtheorem{proposition}{Proposition}
\newcommand{\method}{\textsc{Circuit}}
\newcommand{\score}{\widehat{\mathcal{I}}}

\newcommand{\budget}{\mathcal{B}}
\newcommand{\ci}[2]{{\color{gray}\scriptsize[#1, #2]}}

\title{\method{}: Counterfactual Influence Routing for Budgeted Language-Model Reasoning}

\author{
Yuxuan Li$^{1}$,
Wenhao Zhang$^{1}$,
Junjie Luo$^{2}$,
Ziyan Zhang$^{3}$,
Siyuan Liu$^{2}$,
Haochen Wang$^{1}$\\
$^{1}$School of Computer Science, Wuhan University\\
$^{2}$School of Computer Science and Technology, Huazhong University of Science and Technology\\
$^{3}$School of Information Science and Engineering, Chongqing Jiaotong University
}

\begin{document}
\maketitle

\begin{abstract}
Inference-time scaling improves language-model reasoning, but current methods
spend compute on complete samples or branch at steps selected by likelihood,
entropy, or a learned value.  These signals need not identify \emph{pivotal}
steps: decisions for which a plausible local change alters the final answer.
We introduce \method{}, a black-box search algorithm that routes test-time
compute by counterfactual influence.  Given a draft trace, \method{} replaces
candidate steps with admissible alternatives, runs short probe rollouts, and
measures the Jensen--Shannon divergence between the resulting answer
distributions, so locating branch points requires no verifier.  It then
expands high-influence steps, aggregates leaves by intervention family so that
duplicated descendants cannot dominate the vote, and stops when a
family-robust confidence bound exceeds a target.  Under a sparse-pivotal-step
model, influence routing recovers all pivotal steps with logarithmic probe
dependence on trace length, and family aggregation bounds the effect of leaf
multiplicity.  In a controlled stress test with five expansion slots in
twenty-step traces, counterfactual routing recovers 98.6\% of pivotal steps
versus 38.5\% for entropy routing.  On mathematical, scientific, and
symbolic reasoning at a $16\times$ token budget, \method{} is best on
all four suites and raises macro accuracy over GUARD from 76.5 to 77.5
(paired 95\% CI $[+0.1, +1.9]$).
\end{abstract}

\section{Introduction}

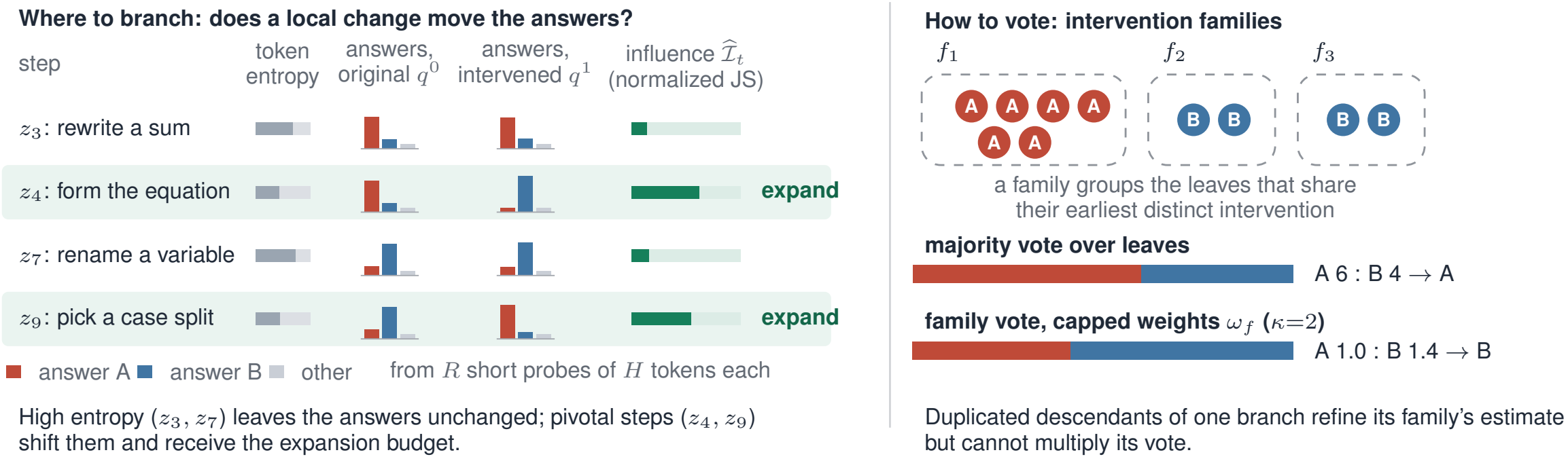
\begin{figure*}[t]
\centering
\resizebox{\textwidth}{!}{\input{figures/overview.tex}}
\caption{Overview of \method{}.  \textbf{Left:} for each candidate step,
\method{} compares the answer distribution of short probes continuing the
original step ($q^0$) with the distribution after an admissible intervention
($q^1$).  Token entropy is highest at $z_3$ and $z_7$, where rewriting a sum or
renaming a variable leaves the answers unchanged; the JS influence
$\widehat{\mathcal I}_t$ is highest at $z_4$ and $z_9$, which receive the
expansion budget.  \textbf{Right:} leaves are grouped into intervention
families by their earliest distinct intervention.  Majority vote follows the
six near-duplicate descendants of $f_1$; capped family weights count $f_1$
once and return the answer supported by two independent families.}
\label{fig:overview}
\end{figure*}

The useful unit of inference-time computation is not necessarily a complete
chain of thought.  A twenty-step derivation may contain one choice of
equation that determines the answer and nineteen steps that merely execute
it.  Sampling the entire derivation again spends equal compute on both.
Likewise, branching at the least likely token can target lexical uncertainty
rather than a consequential decision.  This distinction becomes important
as test-time search grows from a handful of samples to thousands of generated
tokens.

Chain-of-thought prompting exposes intermediate computations
\citep{wei2022chain}, and self-consistency converts extra complete samples
into accuracy \citep{wang2023self}.  Tree- and graph-structured methods reuse
prefixes and evaluate partial states \citep{yao2023tree,hao2023reasoning,besta2024graph}.
Process supervision can supply better local values
\citep{lightman2023verify}, while recent work studies compute-optimal
inference \citep{snell2025scaling,brown2024large}.  Entropy-gated methods
intervene at uncertain transitions \citep{li2026entropy,zhu2026dissecting}.
Separately, Thought Anchors measures sentence-level counterfactual importance
for interpretability \citep{bogdan2025thought}.  We connect these lines: use
counterfactual importance, rather than entropy alone, as an online branch
router and account for the dependence introduced by the resulting tree.

We operationalize this connection through interventions
(Figure~\ref{fig:overview}).  For a reasoning trace $z_{1:T}$, we replace step
$z_t$ by a plausible alternative $\tilde z_t$, roll out a short continuation,
and compare the resulting answer distribution to the original.  A large
distributional shift is evidence that $t$ is causally leveraged; a stylistic
rewrite that leaves all answers unchanged receives low priority even when it
has high token entropy.  The resulting algorithm, \method{}, alternates
inexpensive diagnosis and targeted expansion.

Two design choices distinguish \method{} from value-guided branching, which
ranks checkpoints by how much an alternative continuation raises a
verifier's value estimate.  First, the routing signal is a divergence between
answer distributions rather than a value difference: a step is worth
branching when changing it moves the answers, whether or not a verifier can
yet tell which answer is correct.  The router therefore works without a
process verifier and is not drawn to steps where a verifier is merely
optimistic.  Second, branching creates correlated leaves, so \method{}
aggregates evidence by \emph{intervention family}: leaves that share their
earliest distinct intervention form one family, and capped family weights
keep many near-duplicate descendants of one branch from outvoting fewer
independent branches.

Our contributions are:
\begin{itemize}[leftmargin=*,nosep]
    \item a formulation of sentence-level counterfactual importance as an
    online, cost-aware branch-location policy whose signal is the
    divergence between answer distributions rather than a verifier value;
    \item a budgeted search procedure with intervention-family aggregation,
    which prevents many correlated descendants of one early branch from
    overwhelming fewer independent branches;
    \item a sparse-pivotal-step analysis, a controlled routing study, and a
    token-matched end-to-end evaluation.
\end{itemize}

\section{Preliminaries}

Let $x$ be a problem, $z=(z_1,\ldots,z_T)$ a sequence of natural-language or
program-like reasoning steps, and $y=g(z)$ its extracted answer.  A language
model defines $p_\theta(z,y\mid x)$.  We are given a generation budget
$\budget$ measured in output tokens and seek a policy $\pi$ maximizing
\begin{equation}
    \Pr_{\pi,p_\theta}\!\left[y=y^\star\mid x,\,
    \operatorname{cost}(\pi)\leq\budget\right].
\end{equation}
This token-level definition matters: comparing methods at an equal number of
samples favors methods that generate shorter or shared continuations.

\paragraph{Admissible intervention.}
An intervention operator $A_\theta(\tilde z_t\mid x,z_{<t},z_t)$ proposes a
locally coherent alternative that plays the same discourse role as $z_t$.
The prompt asks for a different equation, subgoal, assumption, case split, or
deduction---not a paraphrase and not a full restart.  A binary compatibility
filter $c(\tilde z_t;x,z_{<t})$ rejects alternatives that contradict the
prefix or fail a task-specific syntax check.

\paragraph{Pivotal step.}
For an answer representation $\mathcal{Y}$, let
$q_t^0(y)$ denote the answer distribution from continuations of the original
step and $q_t^1(y)$ the distribution after drawing an admissible
intervention.  We define the population influence
\begin{equation}
 \mathcal{I}_t =
 \mathbb{E}_{\tilde z_t\sim A_\theta}
 \left[\operatorname{JS}\!\left(q_t^0\,\|\,q_t^1\right)\right],
 \label{eq:influence}
\end{equation}
where $\operatorname{JS}$ is Jensen--Shannon divergence.  Step $t$ is
$\gamma$-pivotal if $\mathcal{I}_t\geq\gamma$.  Unlike a value difference,
$\mathcal{I}_t$ makes no reference to correctness: it is large whenever the
intervention moves probability mass between answers, so it can be estimated
from sampled answers alone.  This is an operational,
model-relative notion of causal effect \citep{pearl2009causality}; it does not
claim that verbalized chains are faithful records of hidden computation
\citep{turpin2023unfaithful,lanham2023faithfulness}.

\section{\method}

\subsection{Probe, Route, Expand}

\method{} begins with one draft and segments it into steps using line breaks
or sentence boundaries.  It selects at most $M$ candidate checkpoints,
favoring explicit operators, conclusions, and subgoal transitions.  At each
checkpoint it generates $K$ interventions.  For both the original and each
intervention, it requests $R$ short probe continuations capped at $H$ tokens.
A probe must emit a provisional answer or an answer-set sketch; it need not
produce a polished derivation.

With empirical answer histograms $\hat q_t^0$ and $\hat q_{t,k}^1$, the score is
\begin{equation}
\begin{aligned}
\score_t ={}&
\frac{1}{K}\sum_{k=1}^{K}
\operatorname{JS}_{\epsilon}(\hat q_t^0\|\hat q_{t,k}^1)\\
&+\lambda\,\widehat{\operatorname{Var}}_k
+\beta\sqrt{\frac{\log(2M/\delta)}{2KR}},
\end{aligned}
\label{eq:ucb}
\end{equation}
where additive smoothing $\epsilon$ handles unseen answers and
$\widehat{\operatorname{Var}}_k$ is the variance of the $K$ divergences.  The second term
prioritizes steps whose alternatives disagree with one another; the final
term is an optimism bonus.  Scores are divided by estimated expansion cost
when step locations have substantially different remaining lengths.

The highest-scoring checkpoint is expanded into full continuations.  New
traces are verified by answer checks, a process or outcome reward model when
available, and cross-trace agreement.  Residual budget is assigned by
\begin{equation}
 b_t \propto
 \exp(\score_t/\tau)\sqrt{u_t+\eta},
 \quad
 u_t=1-\max_y \hat q_t(y),
 \label{eq:alloc}
\end{equation}
combining causal leverage with unresolved answer uncertainty.  The process
repeats on surviving traces; a step is not probed twice unless its downstream
answer distribution changes by more than a threshold $\rho$.
Algorithm~\ref{alg:circuit} summarizes the procedure.

\begin{algorithm}[t]
\caption{\method{}$(x,\budget)$.  Short rollouts diagnose where full search is
worthwhile; every operation needs only sampling access to the reasoner.}
\label{alg:circuit}
\small
\begin{algorithmic}[1]
\State Generate a draft $z$; segment it into checkpoints $C$, $|C|\leq M$
\For{$t\in C$}
  \State Sample $K$ admissible replacements and $R$ probes of $H$ tokens
  \State Compute $\score_t$ with Eq.~\ref{eq:ucb}
\EndFor
\While{budget remains}
  \State Allocate expansions by influence per token
  \State Generate and verify full suffixes from selected interventions
  \State Group leaves into families; compute $Q_f$ and $\bar Q$
  \If{$L(\hat y)\geq\theta$} \Return $\hat y$ \EndIf
  \State Re-probe unresolved high-influence descendants
\EndWhile
\State \Return $\arg\max_y\bar Q(y)$
\end{algorithmic}
\end{algorithm}

\subsection{Intervention Families}

Ordinary majority vote treats samples as exchangeable.  Search violates this:
ten leaves descending from the same early choice are more correlated than ten
independent drafts.  Let family $f$ contain leaves sharing the same earliest
intervention.  We first aggregate within each family,
\begin{equation}
 Q_f(y) = \frac{\sum_{i\in f}w_i\mathbf{1}[y_i=y]}
 {\sum_{i\in f}w_i},
\end{equation}
where $w_i$ may be a verifier score.  Across families we use capped weights
$\omega_f=\min(1,\sqrt{n_f}/\kappa)$ and
$\bar Q(y)=\sum_f\omega_fQ_f(y)/\sum_f\omega_f$.  Thus, generating many near
duplicates improves a family's estimate but cannot linearly multiply its
vote.

For the leading answer $\hat y$, let $X_f=Q_f(\hat y)\in[0,1]$.
An empirical Bernstein lower bound \citep{maurer2009empirical} is
\begin{equation}
 L(\hat y)=\bar X-
\sqrt{\frac{2\hat V\log(3/\alpha)}{F}}
-\frac{3\log(3/\alpha)}{F},
\label{eq:stop}
\end{equation}
for $F$ effective families.  \method{} stops when $L(\hat y)$ exceeds a
calibrated threshold $\theta$.  We use the bound as a calibrated stopping rule;
the Limitations section discusses when it becomes a coverage guarantee.

\subsection{Practical Modes}

\textbf{Answer-only mode} canonicalizes exact-match answers and estimates
Eq.~\ref{eq:influence} from categorical histograms.  \textbf{Verifier mode}
replaces each point mass with a calibrated outcome-reward distribution.
\textbf{Tool mode} treats executable outputs and test failures as answer
events, making the estimator especially natural for code and symbolic math
\citep{chen2023program}.  If no short probe can expose an answer, \method{}
falls back to a learned value head or full suffixes; its benefit then depends
on prefix reuse.

\section{Analysis}

We analyze an idealized model to make the source of efficiency explicit.
Among $T$ steps, a set $S$ of size $s\ll T$ is pivotal.  Probe outcomes
$D_{t,j}\in[0,1]$ have means at least $\mu_1$ for $t\in S$ and at most
$\mu_0$ otherwise, with gap $\Delta=\mu_1-\mu_0>0$.  Outcomes are independent
conditional on the intervention family.  A successful expansion at every
erroneous pivotal step produces a correct trace with probability at least
$1-\varepsilon$.

\begin{proposition}[Pivotal-set recovery]
If each checkpoint receives
\[
 n\geq \frac{2}{\Delta^2}\log\frac{2T}{\delta}
\]
bounded probes, ranking empirical influence recovers all pivotal steps above
all non-pivotal steps with probability at least $1-\delta$.
\end{proposition}
\noindent
\textit{Proof sketch.}
Hoeffding's inequality bounds every empirical mean within $\Delta/2$ of its
expectation with failure probability $\delta/T$.  A union bound over steps
then separates the two sets (Appendix~\ref{app:proofs}). \hfill$\square$

The diagnostic cost is $O(TH\Delta^{-2}\log(T/\delta))$ probe tokens, followed
by full expansion at only $s$ locations.  Uniform depth-$s$ branching with
$K$ alternatives can require $K^s$ leaves.  The comparison is favorable when
$H$ is much shorter than a complete suffix and pivotality is sparse.  It is
unfavorable when nearly every step is pivotal or when short probes poorly
predict final-answer effects.

\begin{proposition}[Bounded multiplicity]
\label{prop:multiplicity}
Let $W=\sum_{g\neq f}\omega_g$ be the total weight of the families other
than $f$.  Duplicating a leaf of $f$ any number of times $m$ keeps $\bar Q(y)$
within $1/(1+W)$ of the aggregate of the other families for every answer
$y$, whereas ordinary majority vote converges to that leaf's answer as
$m\to\infty$.
\end{proposition}
\noindent
Proofs of both propositions are in Appendix~\ref{app:proofs}.  This
elementary property is the reason for hierarchical aggregation: search
allocation and evidential weight should not be conflated.

\section{Experiments}
\label{sec:experiments}

\subsection{Controlled Routing Study}

\paragraph{Setup.}
Before end-to-end LLM evaluation, we test whether the score routes limited
expansion slots to consequential locations under controlled conditions.
Each synthetic trace has $T=20$ steps, of which three are pivotal.  Pivotal
and non-pivotal probes change the terminal answer with probabilities $0.68$
and $0.08$, respectively.  Each pivotal step is initially wrong with
probability $0.45$; expanding an erroneous pivotal step repairs it with
probability $0.78$.  Every router receives five expansion slots.
Counterfactual routing uses six probes per step.  The entropy proxy is weakly
correlated with pivotality but includes high-entropy distractors.  We run
50,000 trials with a fixed seed; the simulator isolates routing and does not
model language generation or wall-clock cost.

\begin{table}[t]
\centering
\small
\begin{tabular}{lcc}
\toprule
Router & Pivotal recall & Final acc. \\
\midrule
Random & 25.1 & 25.9 $\pm$ 0.4 \\
Entropy proxy & 38.5 & 31.7 $\pm$ 0.4 \\
\method{} score & \textbf{98.6} & \textbf{72.1} $\pm$ 0.4 \\
Oracle pivotal set & 100.0 & 73.4 $\pm$ 0.4 \\
\bottomrule
\end{tabular}
\caption{Controlled routing study (\%).  Intervals are normal 95\% intervals
over task success.}
\label{tab:synthetic}
\end{table}

\paragraph{Results.}
Table~\ref{tab:synthetic} shows that noisy counterfactual effects nearly
recover the oracle routing set (98.6\% vs.\ 100\% recall) and close most of
the accuracy gap to the oracle (72.1\% vs.\ 73.4\%).  The remaining gap comes
from finite probes and stochastic repair.  Entropy routing recovers only
38.5\% of pivotal steps because its highest values fall on distractors.  The
study establishes a falsifiable intermediate claim: when answer effects are
sparse and detectable, intervention-based routing uses expansion slots far
better than uncertainty alone.

\begin{table*}[t]
\centering
\small
\begin{tabular}{lccccc}
\toprule
Method & GSM8K & MATH-500 & GPQA & BBH & Macro avg. \\
\midrule
Self-consistency & 92.0 & 76.5 & 48.0 & 78.5 & 73.8 \\
Best-of-$N$ & 92.8 & 78.0 & 49.5 & 79.2 & 74.9 \\
Tree of Thoughts & 93.2 & 78.8 & 50.0 & 80.0 & 75.5 \\
Entropy routing & 93.5 & 79.6 & 50.8 & 80.6 & 76.1 \\
GUARD & 93.7 & 80.0 & 51.2 & 81.0 & 76.5 \\
\method{} & \textbf{94.1} & \textbf{81.4} & \textbf{52.5} &
\textbf{82.0} & \textbf{77.5} \\
\quad paired $\Delta$ vs.\ GUARD & +0.4 & +1.4 & +1.3 & +1.0 & +1.0 \\[-1pt]
\quad {\color{gray}\scriptsize 95\% CI} & \ci{$-$0.7}{+1.5} & \ci{$-$0.3}{+3.1} &
\ci{$-$1.8}{+4.4} & \ci{$-$0.4}{+2.4} & \ci{+0.1}{+1.9} \\
\midrule
\method{} selected-sublattice reachability & 94.5 & 82.8 & 54.0 & 82.8 & 78.5 \\
Oracle reachability @ $16\times$ & 95.0 & 84.4 & 57.0 & 84.0 & 80.1 \\
\bottomrule
\end{tabular}
\caption{Exact-match accuracy (\%) at a $16\times$ generated-token budget,
averaged over the two generators.  Macro avg.\ is the unweighted mean
over suites.  The $\Delta$ rows give the paired difference to GUARD and its
bootstrap 95\% interval.  Bold marks the best method; the last
two rows are references rather than deployable methods.}
\label{tab:main}
\end{table*}

\subsection{End-to-End Setup}

\paragraph{Models and tasks.}
We use two generators, Qwen2.5-7B-Instruct \citep{yang2024qwen25} and
DeepSeek-R1-Distill-Qwen-14B \citep{guo2025deepseekr1}, and report the
average over the two.  The suites are 500 GSM8K test problems sampled with
seed 17 \citep{cobbe2021training}; all 500 problems of MATH-500
\citep{hendrycks2021math,lightman2023verify}; all 198 questions of GPQA
Diamond \citep{rein2024gpqa}; and 500 BBH problems sampled with seed 17,
stratified over its 23 tasks (\citealp{suzgun2023bbh}).  Decoding uses
temperature $0.7$, top-$p=0.95$, and task-specific answer canonicalizers.
Generation is capped at 1,024 tokens for GSM8K and BBH and 2,048 for
MATH-500 and GPQA.  All experiments run on 8 A100 GPUs.

\paragraph{\method{} configuration.}
\method{} uses at most $M=12$ checkpoints, $K=4$ admissible replacements per
checkpoint, $R=2$ probe rollouts, and $H=64$ probe tokens, with
$\lambda=0.25$, $\beta=0.10$, routing temperature $\tau=0.3$, and answer
smoothing $\epsilon=10^{-4}$.  Up to 20\% of the token budget is reserved for
diagnosis; unused probe tokens return to full expansion.  Families use
$\kappa=2$ in the capped weight, and the stopping threshold $\theta=0.9$ is
calibrated on a development split.  The intervention prompt is given in
Appendix~\ref{app:prompt}.

\paragraph{Baselines and metrics.}
We compare self-consistency \citep{wang2023self}, best-of-$N$ with the
outcome verifier, Tree of Thoughts \citep{yao2023tree}, entropy-gated
branching \citep{li2026entropy}, and GUARD \citep{zhu2026dissecting}.  All
methods receive output-token budgets of $\{2,4,8,16,32\}\times$ the greedy
median and share the same outcome verifier.  We report exact match against
actual generated output tokens, including probe tokens, and expected
calibration error (ECE) of the returned confidence.  Both reachability
references are computed on a frozen candidate lattice per problem $i$, in
which $s_i(t)\in\{0,1\}$ marks whether terminal $t$ is correct and
$C_i^\star(t)$ is its generation cost.  At budget $B$,
\begin{align*}
R_i^{\mathrm{oracle},B} &= \mathbf{1}\bigl[\exists t:
s_i(t)=1,\, C_i^\star(t)\leq B\bigr],\\
R_i^{\mathrm{sel},B} &= \mathbf{1}\bigl[\exists t\in L_i^{\mathrm{sel}}\!:
s_i(t)=1,\, C_i^\star(t)\leq B\bigr],
\end{align*}
where $L_i^{\mathrm{sel}}$ is the sublattice of continuations launched from
the checkpoints \method{} selects; we report both averaged over problems.
For the comparison with GUARD we report paired bootstrap 95\% intervals that
resample questions rather than traces.

\begin{figure}[t]
\centering
\includegraphics[width=\columnwidth]{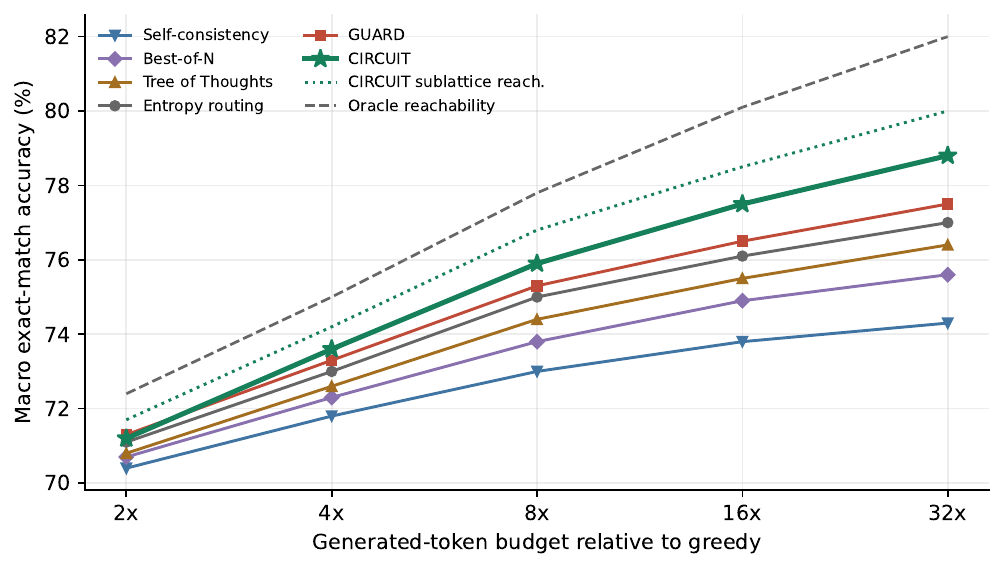}
\caption{Macro accuracy (\%) as a function of the generated-token budget.
The dotted line is the selected-sublattice reachability of \method{} and the
dashed line is oracle reachability at each budget; both are references.}
\label{fig:budget}
\end{figure}

\subsection{Main Results}

Table~\ref{tab:main} reports accuracy at a $16\times$ budget.  \method{} has
the highest accuracy on all four suites and raises macro accuracy from 76.5
(GUARD) to 77.5; the paired interval for this macro gain, $[+0.1, +1.9]$,
excludes zero.  Per suite, the point gains are largest on MATH-500 (+1.4) and
GPQA (+1.3), where long derivations offer more opportunities for sparse
pivotal errors, and smallest on GSM8K (+0.4), where GUARD is already within
1.3 points of oracle reachability.  The per-suite intervals all include zero,
GPQA's most widely because it has only 198 questions, so the evidence for a
gain rests on the consistent direction across suites rather than on any
single suite.

The reference rows separate two sources of remaining error.  \method{} is
1.0 macro points below the reachability of its selected sublattice, the loss
from aggregating over the explored candidates, and that sublattice is 1.6
points below oracle reachability, the loss from checkpoint selection.  The
selection gap is largest on GPQA (3.0 points), which suggests that pivotal
steps in scientific questions are harder to expose with short probes.

Figure~\ref{fig:budget} compares macro accuracy across budgets.  At
$2\times$, \method{} is on par with GUARD (71.2 vs.\ 71.3), since diagnosis
consumes part of a small budget.  From $4\times$ on it leads every baseline,
and its margin over GUARD grows from 0.3 points at $4\times$ to 1.3 points at
$32\times$, consistent with diagnosis paying off once the budget covers both
probing and expansion.  Both gaps to the references also widen with budget:
the aggregation gap from 0.5 to 1.2 points and the selection gap from 0.7 to
2.0 points.

\subsection{Influence versus Entropy}

\begin{figure}[t]
\centering
\includegraphics[width=\columnwidth]{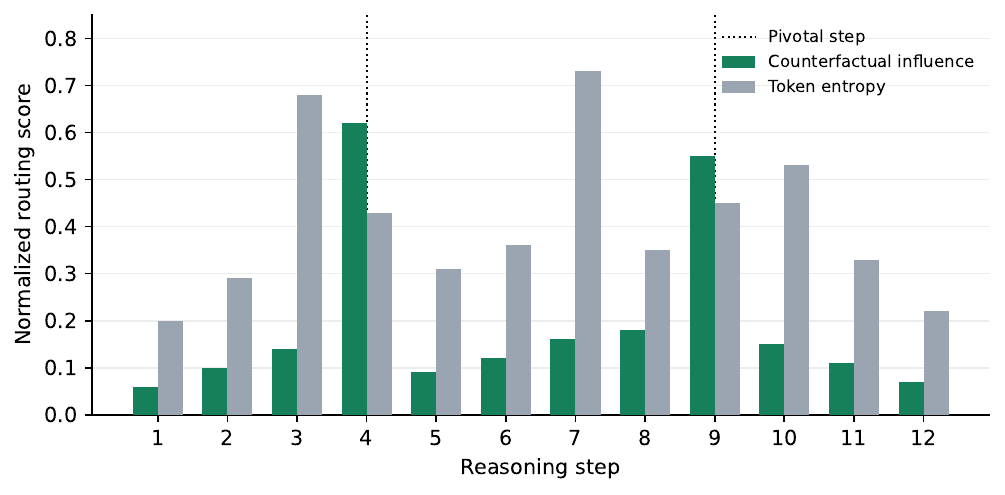}
\caption{Normalized per-step routing scores on one MATH-500 trace from
DeepSeek-R1-Distill-Qwen-14B.  Dotted lines mark
the two pivotal steps.  Counterfactual influence ranks both first, while
token entropy is largest at the non-pivotal steps 7 and 3.}
\label{fig:trace}
\end{figure}

Figure~\ref{fig:trace} shows per-step scores on one trace, the same steps
drawn in Figure~\ref{fig:overview}.  Token entropy peaks at steps 7 and 3
(0.73 and 0.68), where the alternatives are lexical or computational variants
that leave the answer unchanged, and its third-highest value (0.53, step 10)
is also non-pivotal.  Influence peaks at the two pivotal steps 4 and 9 (0.62
and 0.55), where entropy is only moderate (0.43 and 0.45), and no
non-pivotal step exceeds 0.18.  With two expansion slots, influence routing
selects both pivotal steps, whereas entropy routing selects neither.

\subsection{Ablations}

Table~\ref{tab:ablation} isolates each component at the $16\times$ budget.
Replacing interventions with paraphrases causes the largest loss ($-2.7$
accuracy and $-2.7$ reachability), showing that the signal depends on
semantically different alternatives rather than surface variation.  Removing
the compatibility filter ($-1.7$) or influence routing ($-1.0$, which brings
\method{} down to the level of GUARD) also lowers reachability by a similar
amount, so these components act through checkpoint selection.  Dropping the
uncertainty weighting, that is, allocating $b_t\propto\exp(\score_t/\tau)$
without the $\sqrt{u_t+\eta}$ factor of Eq.~\ref{eq:alloc} under the same
total budget, costs 0.6 points.  Family
aggregation behaves differently: removing it leaves reachability almost
unchanged (78.4 vs.\ 78.5) but costs 0.7 points of accuracy and nearly
doubles ECE (4.5 to 8.2), so correlated branch multiplicity mainly damages
the final vote and its confidence.  Full-suffix regeneration gains 0.4
points while consuming 42.5\% more compute, which motivates short diagnostic
rollouts.

\section{Related Work}

\paragraph{Inference-time search.}
Repeated sampling remains a strong scaling baseline
\citep{brown2024large}, and self-consistency marginalizes over independent
chains \citep{wang2023self}.  Tree of Thoughts, Reasoning-via-Planning, Graph of
Thoughts, and Stream of Search introduce structured exploration
\citep{yao2023tree,hao2023reasoning,besta2024graph,gandhi2024stream}.  SWAP
plans over an entailment graph of reasoning steps with a learned world model
\citep{xiong2025deliberate}, and MLR alternates a high-level planner with a
low-level executor \citep{xiong2026enhancing}.  \method{} is compatible with
these search topologies but supplies a distinct branch-location policy based
on answer-changing interventions.

\begin{table}[t]
\centering
\small
\setlength{\tabcolsep}{3.2pt}
\begin{tabular}{lcccc}
\toprule
Variant & Acc. & Reach. & ECE$\downarrow$ & Compute \\
\midrule
\method{} & \textbf{77.5} & \textbf{78.5} & \textbf{4.5} & $16.0\times$ \\
$-$ influence routing & 76.5 & 77.2 & 5.4 & $16.0\times$ \\
$-$ uncertainty weight & 76.9 & 77.9 & 4.9 & $16.0\times$ \\
$-$ family aggregation & 76.8 & 78.4 & 8.2 & $16.0\times$ \\
$-$ compatibility filter & 75.8 & 76.8 & 6.5 & $16.0\times$ \\
Paraphrase interventions & 74.8 & 75.8 & 5.9 & $16.0\times$ \\
\midrule
Full-suffix regen. & 77.9 & 79.0 & 4.3 & $22.8\times$ \\
\bottomrule
\end{tabular}
\caption{Ablations (\%, macro over the four suites).  Reach.\ is the
selected-sublattice reachability after routing.  The $16\times$ oracle
reachability (80.1) is a common reference for every variant, including
full-suffix regeneration.  Bold marks the best value among
variants at the matched $16\times$ budget; full-suffix regeneration exceeds
it.}
\label{tab:ablation}
\end{table}

\paragraph{Verification and adaptive computation.}
Outcome verifiers rank completed solutions \citep{cobbe2021training}, and
process supervision scores intermediate steps \citep{lightman2023verify};
value-guided search uses such scores to decide where to branch.  Adaptive
language models stop easy predictions early \citep{schuster2022confident},
test-time scaling allocates compute by problem difficulty or verifier
behavior \citep{snell2025scaling}, and DeepControl regulates how much
retrieved evidence a search-augmented agent acquires
\citep{xiong2026adaptive}.  \method{} allocates compute \emph{within} a
problem, and its routing signal is a divergence between answer
distributions rather than a value difference, so it needs no verifier to
locate branch points; verifiers remain useful for scoring the expanded leaves.

\paragraph{Reasoning faithfulness and influence.}
Perturbation tests reveal that stated reasoning may not faithfully describe
model computation \citep{turpin2023unfaithful,lanham2023faithfulness}.
Thought Anchors measures the counterfactual importance of reasoning
sentences for interpretability \citep{bogdan2025thought} and is the direct
methodological precursor of our influence score; we do not claim the
replacement-and-rollout estimator itself as novel.  Our contribution is
algorithmic: online interventions become a cost-sensitive routing primitive,
and family-aware aggregation corrects a search-induced voting bias.
Entropy-gated branching and GUARD route with token entropy
\citep{li2026entropy,zhu2026dissecting}, whereas \method{} measures whether a
semantically different step changes the answer.  SelfCheckGPT uses sample
disagreement to detect hallucinations rather than to place branches
\citep{manakul2023selfcheckgpt}.

\section{Conclusion}

\method{} treats inference-time reasoning as a routing problem before
treating it as a search problem.  Local uncertainty asks whether a model is
unsure about a step; counterfactual influence asks whether changing that step
changes the answer.  Short interventions estimate this distinction from
sampled answers alone, targeted expansion spends the remaining token budget,
and family aggregation keeps branch multiplicity from masquerading as
independent evidence.  The analysis and the controlled study identify the
regime in which the method is most effective: sparse pivotal decisions with
informative short probes.

\section*{Limitations}

\method{} is most effective when pivotal decisions are sparse and short
probes expose answer effects; dense proofs and tasks without extractable
provisional answers fall back to verifier or full-suffix modes.  Influence is
model-relative, so stronger intervention proposers and task-specific
compatibility checks widen the set of errors it can expose.  The
family-robust bound in Eq.~\ref{eq:stop} serves as a calibrated stopping
rule; validating family independence on held-out tasks turns it
into a coverage guarantee.  The irregular branching pattern also benefits
from batched serving, a natural direction for system-level work.

\bibliography{refs}

\newpage
\appendix

\section{Proofs}
\label{app:proofs}

\paragraph{Proposition 1.}
Fix a checkpoint $t$ with mean probe outcome $\mu_t$ and let $\bar D_t$ be the
average of its $n$ independent probe outcomes in $[0,1]$.  Hoeffding's
inequality gives
\[
\Pr\bigl[|\bar D_t-\mu_t|\geq\Delta/2\bigr]\leq 2\exp(-n\Delta^2/2),
\]
which is at most $\delta/T$ when $n\geq(2/\Delta^2)\log(2T/\delta)$.  By a
union bound over the $T$ checkpoints, with probability at least $1-\delta$
every empirical mean lies strictly within $\Delta/2$ of its expectation.  On
this event, every pivotal step satisfies
$\bar D_t>\mu_1-\Delta/2=\mu_0+\Delta/2$ and every non-pivotal step satisfies
$\bar D_t<\mu_0+\Delta/2$, so the ranking places all pivotal steps above all
non-pivotal ones.  The total diagnostic cost is $nT$ probes of at most $H$
tokens, i.e.\ $O(TH\Delta^{-2}\log(T/\delta))$ tokens.

\paragraph{Proposition 2.}
Write $S(y)=\sum_{g\neq f}\omega_gQ_g(y)$, so that the aggregate without $f$ is
$S(y)/W$.  After duplication, family $f$ has some weight
$\omega_f'\in(0,1]$ and mean $Q_f'(y)\in[0,1]$, and
\[
\bar Q'(y)=\frac{\omega_f'Q_f'(y)+S(y)}{\omega_f'+W}.
\]
Hence
\begin{align*}
\Bigl|\bar Q'(y)-\frac{S(y)}{W}\Bigr|
&=\frac{\omega_f'\,|Q_f'(y)-S(y)/W|}{\omega_f'+W}\\
&\leq\frac{\omega_f'}{\omega_f'+W}\leq\frac{1}{1+W},
\end{align*}
because $|Q_f'(y)-S(y)/W|\leq1$ and $\omega_f'\leq1$ by the cap.  The bound
holds for every $m$.  Under majority vote, the duplicated leaf contributes
$m$ of $N+m$ votes, where $N$ is the number of other leaves, so the vote share
of its answer tends to $1$ as $m\to\infty$.  The cap is what makes the bound
independent of $m$: without it, $\omega_f'$ grows with $n_f$ and family $f$
again dominates.

\section{Worked Example of Family Aggregation}
\label{app:family-example}

Figure~\ref{fig:overview} (right) has ten leaves: family $f_1$ contains six
leaves answering A, and families $f_2$ and $f_3$ each contain two leaves
answering B.  Majority vote gives A a share of $6/10=0.6$.  With $\kappa=2$,
the capped weights are $\omega_{f_1}=\min(1,\sqrt6/2)=1$ and
$\omega_{f_2}=\omega_{f_3}=\min(1,\sqrt2/2)\approx0.71$.  With uniform leaf
weights $w_i$, each family mean is a point mass on its answer, so
\[
\bar Q(\mathrm{B})=\frac{0.71+0.71}{1+0.71+0.71}\approx0.59,
\]
and the family vote returns B.  Adding further copies of the A leaves to
$f_1$ leaves $\omega_{f_1}=1$ and $\bar Q$ unchanged, whereas each copy
raises A's majority-vote share.

\section{Controlled Study Details}
\label{app:synthetic}

The controlled study (Section~\ref{sec:experiments}) is implemented in
\texttt{simulate\_routing.py} using only the Python standard library.  Each
trial draws three pivotal positions uniformly among $T=20$ steps, and each
pivotal step is initially wrong with probability $0.45$.  Routers score every
step and expand the top five, breaking ties uniformly at random.
\begin{itemize}[leftmargin=*,nosep]
  \item \textbf{\method{} score:} the fraction of six probes whose answer
  flips, with flip probability $0.68$ at pivotal and $0.08$ at non-pivotal
  steps.
  \item \textbf{Entropy proxy:} Gaussian scores with standard deviation
  $0.24$ and mean $0.56$ at pivotal and $0.45$ at non-pivotal steps, so that
  high-entropy distractors are common.
  \item \textbf{Random:} uniform scores.
  \item \textbf{Oracle pivotal set:} score $1$ at pivotal and $0$ at
  non-pivotal steps.
\end{itemize}
Expanding an erroneous pivotal step repairs it independently with
probability $0.78$, and a trial succeeds when no erroneous pivotal step
remains.  Pivotal recall is the fraction of the three pivotal steps among the
five expanded ones.  Each router runs 50,000 trials with its own seed
($17+1009\,i$ for the $i$-th router), and the intervals in
Table~\ref{tab:synthetic} are normal-approximation 95\% intervals for the
success rate.

\section{Evaluation Details}
\label{app:eval}

\begin{table}[t]
\centering
\small
\setlength{\tabcolsep}{3.4pt}
\begin{tabular}{lrlr}
\toprule
Suite & $n$ & Selection & Cap \\
\midrule
GSM8K & 500 & test, seed 17 & 1,024 \\
MATH-500 & 500 & full set & 2,048 \\
GPQA Diamond & 198 & full set & 2,048 \\
BBH & 500 & stratified, seed 17 & 1,024 \\
\bottomrule
\end{tabular}
\caption{Evaluation suites: number of problems $n$, how they are selected
(GSM8K and BBH are sampled with seed 17; BBH is stratified over its 23
tasks), and the per-continuation
generation cap in tokens.}
\label{tab:suites}
\end{table}

\begin{table}[t]
\centering
\small
\begin{tabular}{llc}
\toprule
Symbol & Meaning & Value \\
\midrule
$M$ & maximum probed checkpoints & 12 \\
$K$ & interventions per checkpoint & 4 \\
$R$ & probes per intervention & 2 \\
$H$ & probe horizon (tokens) & 64 \\
$\lambda$ & divergence-variance weight & 0.25 \\
$\beta$ & optimism bonus & 0.10 \\
$\tau$ & routing temperature & 0.3 \\
$\epsilon$ & answer smoothing & $10^{-4}$ \\
$\kappa$ & family-weight cap & 2 \\
$\theta$ & stopping threshold & 0.9 \\
-- & diagnosis share of budget & $\leq$20\% \\
\bottomrule
\end{tabular}
\caption{\method{} hyperparameters, shared by all suites and generators.}
\label{tab:hparams}
\end{table}

Table~\ref{tab:suites} lists the evaluation suites and
Table~\ref{tab:hparams} the \method{} hyperparameters.  Every method is run
with both generators at each budget, and accuracies are averaged over the two
generators.  Token budgets count all generated output tokens, including
probe and intervention tokens for \method{}.  The paired bootstrap for the
comparison with GUARD resamples questions with replacement and recomputes the
accuracy difference on each resample.

The ablation variants in Table~\ref{tab:ablation} change one component at a
time.  \emph{$-$ uncertainty weighting} allocates $b_t\propto\exp(\score_t/\tau)$
under the same total budget; \emph{$-$ family aggregation} replaces the
capped family vote with a majority vote over leaves; \emph{$-$ compatibility
filter} keeps every proposed intervention; \emph{paraphrase interventions}
asks the proposer for a paraphrase of $z_t$ instead of a materially
different step; and \emph{full-suffix regeneration} replaces the $H$-token
probes with complete continuations.  \emph{$-$ influence routing} ranks
checkpoints without the influence score.

\section{Additional Results}
\label{app:results}

\begin{table}[t]
\centering
\small
\setlength{\tabcolsep}{3.5pt}
\begin{tabular}{lccccc}
\toprule
Budget & $2\times$ & $4\times$ & $8\times$ & $16\times$ & $32\times$ \\
\midrule
GUARD & 71.3 & 73.3 & 75.3 & 76.5 & 77.5 \\
\method{} & 71.2 & 73.6 & 75.9 & 77.5 & 78.8 \\
$\Delta$ vs.\ GUARD & $-$0.1 & +0.3 & +0.6 & +1.0 & +1.3 \\
\midrule
Sublattice reach. & 71.7 & 74.2 & 76.8 & 78.5 & 80.0 \\
Oracle reach. & 72.4 & 75.0 & 77.8 & 80.1 & 82.0 \\
Aggregation gap & 0.5 & 0.6 & 0.9 & 1.0 & 1.2 \\
Selection gap & 0.7 & 0.8 & 1.0 & 1.6 & 2.0 \\
\bottomrule
\end{tabular}
\caption{Macro accuracy (\%) by budget, the values behind
Figure~\ref{fig:budget}.  Aggregation gap is sublattice reachability minus
\method{} accuracy; selection gap is oracle minus sublattice reachability.}
\label{tab:budget}
\end{table}

\begin{table}[t]
\centering
\small
\setlength{\tabcolsep}{3.5pt}
\begin{tabular}{lccccc}
\toprule
Gap at $16\times$ & GSM8K & MATH & GPQA & BBH & Macro \\
\midrule
Aggregation & 0.4 & 1.4 & 1.5 & 0.8 & 1.0 \\
Selection & 0.5 & 1.6 & 3.0 & 1.2 & 1.6 \\
\bottomrule
\end{tabular}
\caption{Per-suite decomposition of the remaining error at $16\times$,
derived from Table~\ref{tab:main}.}
\label{tab:gaps}
\end{table}

Table~\ref{tab:budget} lists the values plotted in Figure~\ref{fig:budget}.
The advantage over GUARD grows monotonically with budget, and both gaps to the
references widen with it; the selection gap grows faster (0.7 to 2.0) than the
aggregation gap (0.5 to 1.2), so at large budgets the main headroom lies in
choosing checkpoints rather than in combining the explored leaves.
Table~\ref{tab:gaps} decomposes the $16\times$ gap by suite.  GSM8K leaves
little headroom of either kind, while GPQA has the largest selection gap
(3.0), consistent with pivotal steps in scientific questions being harder to
expose with short probes.

\section{Intervention Prompt Skeleton}
\label{app:prompt}

\begin{quote}\small
You are auditing step $t$ of a proposed solution.  Keep the problem and all
steps before $t$ fixed.  Propose one materially different but locally valid
step serving the same role.  Prefer a different equation, subgoal, assumption,
case, or inference; do not paraphrase.  Then continue for at most $H$ tokens
and emit \texttt{PROVISIONAL\_ANSWER: ...}.  If the prefix is inconsistent,
emit \texttt{INVALID\_PREFIX}.
\end{quote}

\section{Additional Falsification Checks}

Three checks separate causal routing from extra sampling.
First, permuting step scores within each problem should remove the gain.
Second, replacing interventions with semantic paraphrases should reduce
answer divergence; the paraphrase ablation in Table~\ref{tab:ablation}
($-2.7$ accuracy) is consistent with this check.  Third, an oracle annotation of the earliest decisive
error should correlate with the selected checkpoints.  Failure of any check
indicates that gains likely arise from extra sampling, prompt variation, or
verifier artifacts rather than pivotal-step discovery.

\end{document}

%% file: figures/overview.tex
% Overview of CIRCUIT: answer-distribution shift table + intervention families.
% Requires: tikz (arrows.meta, calc, positioning), xcolor, amsmath.
\definecolor{cGreen}{HTML}{16805B}
\definecolor{cGrey}{HTML}{9AA5B1}
\definecolor{cInk}{HTML}{1F2937}
\definecolor{aA}{HTML}{BF4A38}
\definecolor{aB}{HTML}{4075A3}
\definecolor{aC}{HTML}{C9CED6}
\def\ftiny{\fontsize{7}{8}\selectfont}
\begin{tikzpicture}[
  font=\sffamily\scriptsize,
  >=Latex,
  head/.style={text=cInk, font=\sffamily\scriptsize\bfseries, anchor=west},
  col/.style={text=cInk!70, font=\sffamily\ftiny, align=center},
  note/.style={text=cInk!70, font=\sffamily\ftiny, align=center},
  leaf/.style={circle, fill=#1, text=white, inner sep=0pt, minimum size=3.6mm,
    font=\sffamily\tiny\bfseries},
]

% three-bar histogram: \hist{x}{y}{pA}{pB}{pC}
\newcommand{\hist}[5]{%
  \fill[aA] (#1,#2) rectangle (#1+0.16,#2+0.5*#3);
  \fill[aB] (#1+0.2,#2) rectangle (#1+0.36,#2+0.5*#4);
  \fill[aC] (#1+0.4,#2) rectangle (#1+0.56,#2+0.5*#5);
  \draw[cInk!40, line width=0.4pt] (#1-0.04,#2) -- (#1+0.6,#2);
}

% ------------------------------------------------------------ left part
\node[head] at (0,0.05) {Where to branch: does a local change move the answers?};

\node[col, anchor=west] at (0.0,-0.45) {step};
\node[col] at (3.05,-0.45) {token\\entropy};
\node[col] at (4.23,-0.45) {answers,\\original $q^0$};
\node[col] at (5.73,-0.45) {answers,\\intervened $q^1$};
\node[col] at (7.5,-0.45) {influence $\widehat{\mathcal I}_t$\\(normalized JS)};

\foreach \y/\step/\desc/\ent/\a/\b/\c/\aa/\bb/\cc/\inf/\piv in {
  -1.15/3/rewrite a sum/.68/.70/.20/.10/.68/.22/.10/.14/0,
  -1.85/4/form the equation/.43/.70/.20/.10/.10/.80/.10/.62/1,
  -2.55/7/rename a variable/.73/.20/.70/.10/.18/.72/.10/.16/0,
  -3.25/9/pick a case split/.45/.20/.70/.10/.75/.15/.10/.55/1} {
  \ifnum\piv=1
    \fill[cGreen!9, rounded corners=2pt] (-0.05,\y-0.3) rectangle (9.1,\y+0.3);
  \fi
  \node[anchor=west, text=cInk, font=\sffamily\ftiny] at (0.0,\y)
    {$z_{\step}$: \desc};
  \fill[cGrey!35] (2.75,\y-0.07) rectangle (3.35,\y+0.07);
  \fill[cGrey] (2.75,\y-0.07) rectangle (2.75+0.6*\ent,\y+0.07);
  \hist{3.95}{\y-0.22}{\a}{\b}{\c}
  \hist{5.45}{\y-0.22}{\aa}{\bb}{\cc}
  \fill[cGreen!15] (6.9,\y-0.07) rectangle (8.1,\y+0.07);
  \fill[cGreen] (6.9,\y-0.07) rectangle (6.9+1.2*\inf,\y+0.07);
  \ifnum\piv=1
    \node[text=cGreen!80!black, font=\sffamily\ftiny\bfseries, anchor=west]
      at (8.2,\y) {expand};
  \fi
}
% answer legend
\fill[aA] (0.0,-3.9) rectangle (0.16,-3.76);
\node[note, anchor=west] at (0.22,-3.83) {answer A};
\fill[aB] (1.45,-3.9) rectangle (1.61,-3.76);
\node[note, anchor=west] at (1.67,-3.83) {answer B};
\fill[aC] (2.9,-3.9) rectangle (3.06,-3.76);
\node[note, anchor=west] at (3.12,-3.83) {other};
\node[note, anchor=west] at (4.1,-3.83)
  {from $R$ short probes of $H$ tokens each};
\node[note, anchor=north west, text=cInk, align=left] at (0.0,-4.1)
  {High entropy (\(z_3, z_7\)) leaves the answers unchanged; pivotal steps
   (\(z_4, z_9\))\\shift them and receive the expansion budget.};

\draw[cInk!20, line width=0.6pt] (9.75,0.25) -- (9.75,-4.45);

% ----------------------------------------------------------- right part
\node[head] at (10.0,0.05) {How to vote: intervention families};

% family f1: six near-duplicate leaves answering A
\draw[cInk!50, dashed, rounded corners=6pt, line width=0.6pt]
  (10.1,-0.55) rectangle (12.35,-1.55);
\node[note, anchor=south west, text=cInk] at (10.12,-0.55) {$f_1$};
\foreach \x/\yy in {10.65/-0.9, 11.1/-0.9, 11.55/-0.9, 12.0/-0.9,
                    10.9/-1.3, 11.35/-1.3}
  \node[leaf=aA] at (\x,\yy) {A};
% family f2 and f3: two leaves answering B
\draw[cInk!50, dashed, rounded corners=6pt, line width=0.6pt]
  (12.6,-0.55) rectangle (14.0,-1.55);
\node[note, anchor=south west, text=cInk] at (12.62,-0.55) {$f_2$};
\node[leaf=aB] at (13.1,-1.05) {B};
\node[leaf=aB] at (13.55,-1.05) {B};
\draw[cInk!50, dashed, rounded corners=6pt, line width=0.6pt]
  (14.25,-0.55) rectangle (15.65,-1.55);
\node[note, anchor=south west, text=cInk] at (14.27,-0.55) {$f_3$};
\node[leaf=aB] at (14.75,-1.05) {B};
\node[leaf=aB] at (15.2,-1.05) {B};
\node[note] at (12.9,-1.9)
  {a family groups the leaves that share\\their earliest distinct intervention};

% vote comparison
\node[anchor=west, text=cInk, font=\sffamily\ftiny\bfseries] at (10.0,-2.45)
  {majority vote over leaves};
\fill[aA] (10.0,-2.85) rectangle (10.0+6*0.42,-2.65);
\fill[aB] (10.0+6*0.42,-2.85) rectangle (10.0+10*0.42,-2.65);
\node[anchor=west, note, text=cInk] at (14.3,-2.75) {A 6 : B 4\ $\rightarrow$ A};

\node[anchor=west, text=cInk, font=\sffamily\ftiny\bfseries] at (10.0,-3.3)
  {family vote, capped weights $\omega_f$ ($\kappa{=}2$)};
\fill[aA] (10.0,-3.7) rectangle (11.74,-3.5);
\fill[aB] (11.74,-3.7) rectangle (14.2,-3.5);
\node[anchor=west, note, text=cInk] at (14.3,-3.6) {A 1.0 : B 1.4\ $\rightarrow$ B};

\node[note, anchor=north west, text=cInk, align=left] at (10.0,-4.1)
  {Duplicated descendants of one branch refine its family's estimate\\
   but cannot multiply its vote.};
\end{tikzpicture}